\pdfoutput=1
\documentclass{article}

\PassOptionsToPackage{numbers,compress}{natbib}

\usepackage[dblblindworkshop,final]{neurips_2026}

\workshoptitle{2nd Workshop on Agentic AI Benchmarks and Applications for Enterprise Tasks}

\usepackage[utf8]{inputenc}
\usepackage[T1]{fontenc}
\usepackage{amsmath}
\usepackage{amsfonts}
\usepackage{booktabs}
\usepackage{float}
\usepackage{graphicx}
\usepackage{microtype}
\usepackage{xcolor}
\usepackage{hyperref}
\usepackage{url}

\usepackage{listings}
\lstdefinestyle{promptstyle}{
  basicstyle=\ttfamily\small,
  breaklines=true,
  breakatwhitespace=false,
  columns=fullflexible,
  keepspaces=true,
  showstringspaces=false,
  upquote=true,
  frame=single,
  framesep=5pt,
  xleftmargin=0pt,
  aboveskip=1em,
  belowskip=1em,
}

\title{From Enterprise Pipelines to Agent Context:\\
Distilling Compact Models for Schema Lineage}

\author{%
  Yi-Wei Chen \\
  Microsoft \\
  Redmond, WA \\
  \texttt{yiweichen@microsoft.com}
  \And
  Jiaqi Yin$^{*}$ \\
  Individual Researcher \\
  San Francisco, CA \\
  \texttt{jiaqiyin@yahoo.com}
  \AND
  Meng-Lung Lee$^{*}$ \\
  Individual Researcher \\
  Seattle, WA \\
  \texttt{leemenglung1012@gmail.com}
  \And
  Xiya Liu \\
  Microsoft \\
  Redmond, WA \\
  \texttt{Xiya.Liu@microsoft.com}
}

\begin{document}

\maketitle

{\renewcommand{\thefootnote}{}%
\footnotetext{$^{*}$Work done while at Microsoft.}}

\begin{abstract}
Enterprise data pipelines encode operational knowledge in multilingual
scripts, yet coding and data agents struggle to recover the long-range
dependencies, transformations, and aggregations needed to interpret derived
columns.  We present a compact-model framework that converts production
pipeline code into target-specific schema lineage for downstream agents.
GPT-4.1 transforms expert annotations into reasoning traces and structured
answers.  Traces whose final answers score above 0.95 under the Schema Lineage
Composite Evaluation (SLiCE) are used for supervised fine-tuning of
Qwen2.5-Coder-7B, followed by group relative policy optimization with Graded
SLiCE, a reward that retains hard validity constraints while providing
component-level partial credit.  The resulting 7B model reaches GPT-4o-level
pipeline-macro SLiCE (0.5843 vs.\ 0.5764) under the same evaluator.  Supplying
its lineage to a text-to-SQL agent increases execution accuracy on
lineage-dependent questions from 27.4\% with matched metadata but no lineage to
75.0\%.  These results show that a compact, locally deployable task-specialized
model can recover structured knowledge from enterprise code and make it useful
to downstream agents.
The project is available at \url{https://github.com/YIWEI-CHEN/lineage-lm}.
\end{abstract}

\section{Introduction}
Enterprise data pipelines encode provenance and business logic across
production transformations~\citep{yin2025schema}.  Target-specific schema lineage
exposes this knowledge as structured source fields, tables, transformations, and
aggregations for downstream analysis.  Schema encoding and linking are central
to text-to-SQL~\citep{wang2020ratsql}, while graph-structured context improves
retrieval-augmented generation (RAG) over large corpora~\citep{edge2024graphrag}.
Yet enterprise scripts are often proprietary, creating privacy constraints, and
a frontier-model call for every target column is costly.  We therefore seek
compact, task-specialized models through domain and task
adaptation~\citep{gururangan2020dont,hsieh2023distilling,wei2024magicoder}.

\begin{figure}[t]
  \centering
  \includegraphics[width=\linewidth]{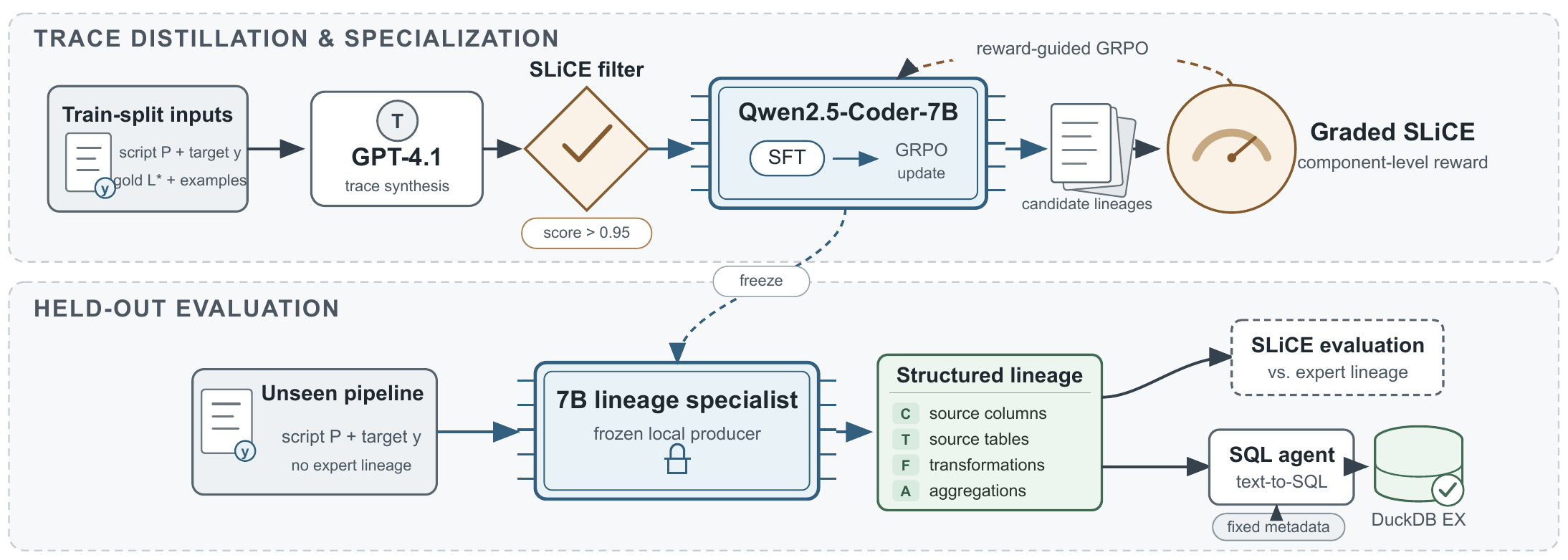}
  \caption{Framework overview.  GPT-4.1 produces SLiCE-filtered
  reasoning-and-answer records for SFT and Graded SLiCE GRPO.  On held-out
  pipelines, the frozen 7B model supplies four-component lineage to extraction
  and text-to-SQL evaluation.}
  \label{fig:overview}
\end{figure}

We propose two-stage fine-tuning of Qwen2.5-Coder-7B~\citep{hui2024qwen25coder}
to extract target-specific lineage from multilingual scripts.  The Schema
Lineage Composite Evaluation (SLiCE)~\citep{yin2025schema} combines hard format
and source validity constraints with continuous semantic similarity scores.
First,
GPT-4.1~\citep{openai2025gpt41} expands expert annotations and human exemplars
into reasoning-and-answer records; those
above 0.95 SLiCE supervise SFT.  GRPO then optimizes our new Graded SLiCE reward,
retaining invalid-output rejection while giving partial credit to source
recovery and semantic components (Figure~\ref{fig:overview}).

We benchmark the fine-tuned 7B specialist against GPT-4o and the open-weight
models under the same evaluator.  Graded SLiCE GRPO reaches
GPT-4o-level pipeline-macro
SLiCE (0.5843 vs.\ 0.5764), above Gemma~\citep{gemmateam2026gemma4} (0.5324) and Qwen-32B~\citep{hui2024qwen25coder} (0.4743) but
below Devstral~\citep{mistralai2025devstral2} (0.6106), demonstrating strong compact-model lineage capability.
Its lineage raises text-to-SQL execution accuracy from 0.274 under matched
metadata without lineage to 0.750, confirming downstream utility.

\section{Methodology}

\subsection{Target-specific schema lineage}

Let $P$ denote a multi-stage data pipeline and $y$ a target column in its
output table.  The task is to recover the structured lineage
$L(P,y)=(C,T,F,A)$, where $C$ is the set of source columns contributing to
$y$, $T$ is the set of corresponding source tables, $F$ contains the ordered
transformations applied to those sources, and $A$ describes aggregation
operations and grouping keys.
Code in the same pipeline that does not affect $y$ is excluded from its lineage.

A predicted lineage $\widehat{L}$ is evaluated against
an expert-annotated gold-standard lineage $L^*$ by Schema
Lineage Composite Evaluation (SLiCE) metric~\citep{yin2025schema}, which
integrates structural
validity~\citep{guo2025deepseekr1} and semantic
correctness~\citep{codebleu} into a single value
$\mathrm{SLiCE}(\widehat{L},L^*)\in[0,1]$:

\begin{equation}
 \begin{aligned}
 \mathrm{SLiCE}(\widehat{L},L^*)
   &=M_{\mathrm{fmt}}(\widehat{L})
     M_{\mathrm{src}}(\widehat{L},L^*)B,\\
 B&=\omega_{\mathrm{tbl}}M_{\mathrm{tbl}}(\widehat{L},L^*)
   +\omega_{\mathrm{trf}}M_{\mathrm{trf}}(\widehat{L},L^*)
   +\omega_{\mathrm{agg}}M_{\mathrm{agg}}(\widehat{L},L^*).
 \end{aligned}
 \label{eq:slice}
\end{equation}

The format score $M_{\mathrm{fmt}}\in\{0,1\}$ indicates whether the prediction
has the required four-field format, while
the source score $M_{\mathrm{src}}\in\{0,1\}$ indicates exact agreement between
the predicted and gold source-column sets.
The component scores
$M_{\mathrm{tbl}}$,
$M_{\mathrm{trf}}$, and
$M_{\mathrm{agg}}\in[0,1]$ measure the similarity between the
predicted and gold tables, transformations, and aggregations, respectively.
Following the original SLiCE configuration~\citep{yin2025schema}, we use
$(\omega_{\mathrm{tbl}},\omega_{\mathrm{trf}},\omega_{\mathrm{agg}})
=(0.4,0.4,0.2)$.

\subsection{Graded SLiCE reward and GRPO}

Using SLiCE directly as the reward creates a known sample-efficiency problem~\citep{yu2025dapo} in GRPO-style
training~\citep{shao2024deepseekmath}.
In Eq.~\ref{eq:slice},
$M_{\mathrm{fmt}}$ and $M_{\mathrm{src}}$ are binary multipliers.
An unparseable answer is rejected; an invalid four-field
structure sets $M_{\mathrm{fmt}}=0$, while any missing or extra source column
sets the exact-match $M_{\mathrm{src}}=0$.
If either multiplier is zero, the entire reward becomes zero.
Partially correct candidates therefore collapse into an all-zero group with no within-group learning signal.

Rather than discard and resample flat groups, we adopt
multi-granularity verifier feedback for code, where fractional
test and error feedback is more informative than a single pass/fail outcome
\citep{liu2023rltf}.
Let $s$ be set F1 between predicted and gold source
columns.  We propose the new training reward
\begin{equation}
  R_{\mathrm{graded}}=
  \begin{cases}
  0, & \text{if the answer is unparseable or format-invalid},\\
  \lambda_{\mathrm{val}}+\lambda_{\mathrm{src}}s
    +\lambda_{\mathrm{sem}}sB, & \text{otherwise}.
  \end{cases}
  \label{eq:graded}
\end{equation}
The hard parse/format requirement is retained.  We set
$(\lambda_{\mathrm{val}},\lambda_{\mathrm{src}},\lambda_{\mathrm{sem}})
=(0.15,0.25,0.60)$: the terms reward valid structure, partial source recovery,
and the semantic body in proportion to source overlap.  Multiplying $B$ by $s$
prevents fluent wrong-source content from earning full semantic credit.
 Final model quality is always reported with SLiCE in Eq.~\ref{eq:slice}, not the Graded SLiCE
training reward.

\subsection{Teacher distillation, SFT, and RFT}

As shown in Figure~\ref{fig:overview}, teacher-generated rationales and explanation traces can provide
compact students with task-solving supervision beyond final labels
\citep{hsieh2023distilling,mukherjee2023orca}.  For each annotated target, the
GPT-4.1 teacher receives the complete pipeline script, target request, expert
lineage, and pipeline-specific human reasoning exemplars, then produces a
derivation followed by the required four-field answer.  We sample up to three
rounds and accept a record only when its final answer scores SLiCE $>0.95$.
This answer-based filtering certifies the structured final
answer, not the faithfulness of every reasoning step~\citep{zelikman2022star}.

The accepted teacher corpus contains 1,700 records across 50 pipelines.  Only
the 999 records belonging to the 28 training pipelines enter completion-only
LoRA SFT of Qwen2.5-Coder-7B Base~\citep{hui2024qwen25coder}.  SFT teaches the
compact model the expected evidence-to-lineage derivation and four-field output
protocol, providing a task-specific policy initialization.  Only then do we
apply reinforcement fine-tuning (RFT) using SLiCE~\citep{yin2025schema} or Graded SLiCE,
following the SFT-to-RL pattern~\citep{luong2024reft,guo2025deepseekr1}.

\section{Experiments}

\subsection{Compact-model schema lineage extraction}
We compare the specialized 7B lineage producer with general and open-weight
models under the frozen evaluator (Figure~\ref{fig:overview}); full settings
are in Appendix~\ref{app:setup}.

\begin{table}[H]
  \caption{Schema-lineage extraction under the frozen evaluator.  Pipeline and
  Column are SLiCE macro-averages over pipelines and target columns; Parse is
  the structured-answer rate.  Pipeline is primary.}
  \label{tab:dev-results}
  \centering
  \small
  \setlength{\tabcolsep}{4.5pt}
  \begin{tabular}{@{}lrrr@{}}
    \toprule
    Model or training stage & Pipeline & Column & Parse \\
    \midrule
    Qwen2.5-Coder-7B~\citep{hui2024qwen25coder} & 0.1392 & 0.1883 & 78.97\% \\
    $+$ SFT & 0.5233 & 0.6351 & 93.85\% \\
    $+$ SLiCE GRPO & 0.5565 & 0.6826 & 97.44\% \\
    $+$ Graded SLiCE GRPO & \textbf{0.5843} & 0.6717 & 95.90\% \\
    \midrule
    GPT-4o~\citep{openai2024gpt4o} & 0.5764 & 0.7424 & 100.00\% \\
    GPT-5.6 Sol Medium~\citep{openai2026gpt56} & 0.6093 & 0.6044 & 100.00\% \\
    Qwen3.6-27B~\citep{qwenteam2026qwen36} & \textbf{0.6738} & 0.7962 & 96.92\% \\
    Devstral-Small-2-24B~\citep{mistralai2025devstral2} & 0.6106 & 0.7562 & 98.97\% \\
    Gemma-4-12B~\citep{gemmateam2026gemma4} & 0.5324 & 0.5894 & 97.44\% \\
    Qwen2.5-Coder-32B~\citep{hui2024qwen25coder} & 0.4743 & 0.6362 & 100.00\% \\
    \bottomrule
  \end{tabular}
\end{table}

Table~\ref{tab:dev-results} shows that the compact 7B model benefits
 from our two-stage fine-tuning framework.  SFT produces the
largest gain, raising pipeline-macro SLiCE from 0.1392 to 0.5233, which
indicates that the base model learns the task-specific reasoning and four-field
output protocol; Graded SLiCE GRPO further raises performance to 0.5843.  The
resulting 7B specialist outperforms the much larger Qwen2.5-Coder-32B
baseline (0.4743), indicating that task-specific fine-tuning can outweigh parameter
scale on this extraction benchmark.
Under the same evaluator, the specialized 7B model is
also competitive with GPT-4o (0.5843 vs.\ 0.5764).  Across model families and
generations, it exceeds Gemma-4-12B (0.5324), but remains below
Devstral-Small-2-24B (0.6106) and Qwen3.6-27B (0.6738), locating its performance
among contemporary open-weight baselines.  These comparisons support
task-specific parity on schema lineage extraction, not general coding-model
parity.

\subsection{Agentic text-to-SQL evaluation}

To test downstream utility, we supply each 7B producer's predicted lineage to a
separate GPT-5.6 Sol Medium SQL agent; full settings are in
Appendix~\ref{app:setup}.

\begin{table}[H]
  \caption{Agentic text-to-SQL results by supplied lineage.  Lineage EX covers
  lineage-dependent questions; First is first-attempt EX; Silent error is
  executable but semantically incorrect SQL.}
  \label{tab:downstream-results}
  \centering
  \small
  \setlength{\tabcolsep}{4.5pt}
  \begin{tabular}{@{}lrrr@{}}
    \toprule
    Lineage supplied to SQL agent & Lineage EX & First & Silent error \\
    \midrule
    No lineage & 0.274 & 0.214 & 0.726 \\
    SFT lineage & 0.726 & 0.655 & 0.274 \\
    SLiCE-GRPO lineage & 0.702 & 0.607 & 0.298 \\
    Graded-SLiCE-GRPO lineage & \textbf{0.750} & \textbf{0.690} & \textbf{0.250} \\
    Expert lineage & 1.000 & 0.869 & 0.000 \\
    \bottomrule
  \end{tabular}
\end{table}

In Table~\ref{tab:downstream-results}, all learned producers
raise lineage-dependent EX from 0.274 to 0.702--0.750 compared with the no-lineage control,
showing that the extracted lineage provides actionable context for SQL generation.
Graded-SLiCE-GRPO lineage is the strongest learned
condition, attaining 0.750 lineage EX
and reducing silent errors from 0.726 to 0.250.
Expert lineage reaches 1.000 lineage EX
with no silent errors, indicating that lineage-producer quality remains a
downstream bottleneck.  The central result is therefore the utility of learned
compact-model lineage relative to no lineage; differences among the three
training checkpoints are secondary.

\vspace{-0.8\baselineskip}
\section{Related Work}

\looseness=-1
Task-specialized small models reduce deployment cost and latency
\citep{belcak2025small}, transfer service-model behavior to local models under
privacy constraints~\citep{park2025llamaduo}, and support industrial
chip-design workflows~\citep{liu2023chipnemo}.  We extend this local-specialist
direction to structured lineage extraction and downstream agent grounding.

\looseness=-1
Schema-grounding methods align physical fields with business terms
\citep{tuteja2026grounding}, match attributes across schemas
\citep{parciak2024schema}, or recover table- and operator-level lineage from
synthetic scripts~\citep{li2025lineage}.  We instead recover target-specific
sources, transformations, and aggregations from real multilingual enterprise
pipelines through two-stage compact-model fine-tuning.

\looseness=-1
Post-training progressed from InstructGPT's SFT--reward-model--PPO recipe
\citep{ouyang2022training} to T\"ulu~3 RLVR~\citep{lambert2025tulu3},
critic-free GRPO~\citep{shao2024deepseekmath}, and DeepSeek-R1's cold-start,
multistage SFT/RL~\citep{guo2025deepseekr1}.  For SLiCE, hard format and source
validity constraints erase partial credit; Graded SLiCE preserves invalid-output rejection
while exposing source- and component-level feedback.

\vspace{-0.8\baselineskip}
\section{Conclusion}

\looseness=-1
We present a framework that converts multilingual enterprise pipeline scripts
into target-specific schema lineage with a compact task-specialized model.  It
uses GPT-4.1-generated, SLiCE-filtered reasoning traces for SFT, followed by
GRPO with a Graded SLiCE reward.  The resulting 7B model reaches GPT-4o-level
pipeline-macro SLiCE, and its lineage raises lineage-dependent text-to-SQL EX
from 0.274 to 0.750.

\looseness=-1
The remaining challenges are extending the benchmark and advancing learning signal.
Future datasets should organize pipelines by business family and production DAG, add
independently sampled pipelines, and support family-
and DAG-disjoint evaluation.  Graded SLiCE remains an answer-level reward;
richer trace-, graph-, and execution-aware signals, together with
verifier-approved traces from multiple teachers, could diversify supervision
and make RL fine-tuning more robust.

\looseness=-1
Enterprise pipeline scripts contain operational knowledge that is often
difficult to document, transfer, and reuse.  By converting this knowledge into
accurate, context-rich schema lineage, our framework can improve institutional
knowledge preservation, data governance, and analytical reproducibility, while
providing better grounded context for AI-assisted analytical workflows.
Compact task-specialized models further make this capability practical for
organizations with privacy, latency, or cost constraints and can reduce the need
to send proprietary code to external services.  Because extracted lineage may
encode sensitive business logic, deployments should retain appropriate access
controls and provenance protections.

\begin{ack}
We thank Lili Che and Naga Sai Kiran Kambhampati for curating the pipeline
scripts and annotating the schema lineage that made this work possible, and
Cheng Wu for supporting this project.
\end{ack}

\bibliographystyle{unsrtnat}
\bibliography{references}

\begin{thebibliography}{29}
\providecommand{\natexlab}[1]{#1}
\providecommand{\url}[1]{\texttt{#1}}
\expandafter\ifx\csname urlstyle\endcsname\relax
  \providecommand{\doi}[1]{doi: #1}\else
  \providecommand{\doi}{doi: \begingroup \urlstyle{rm}\Url}\fi

\bibitem[Yin et~al.(2025)Yin, Chen, Lee, and Liu]{yin2025schema}
Jiaqi Yin, Yi-Wei Chen, Meng-Lung Lee, and Xiya Liu.
\newblock Schema lineage extraction at scale: Multilingual pipelines, composite
  evaluation, and language-model benchmarks.
\newblock \emph{arXiv preprint arXiv:2508.07179}, 2025.
\newblock URL \url{https://arxiv.org/abs/2508.07179}.

\bibitem[Wang et~al.(2020)Wang, Shin, Liu, Polozov, and
  Richardson]{wang2020ratsql}
Bailin Wang, Richard Shin, Xiaodong Liu, Oleksandr Polozov, and Matthew
  Richardson.
\newblock {RAT-SQL}: Relation-aware schema encoding and linking for
  text-to-{SQL} parsers.
\newblock In \emph{Proceedings of the 58th Annual Meeting of the Association
  for Computational Linguistics}, pages 7567--7578. Association for
  Computational Linguistics, 2020.
\newblock \doi{10.18653/v1/2020.acl-main.677}.
\newblock URL \url{https://aclanthology.org/2020.acl-main.677/}.

\bibitem[Edge et~al.(2024)Edge, Trinh, Cheng, Bradley, Chao, Mody, Truitt, and
  Larson]{edge2024graphrag}
Darren Edge, Ha~Trinh, Newman Cheng, Joshua Bradley, Alex Chao, Apurva Mody,
  Steven Truitt, and Jonathan Larson.
\newblock From local to global: A graph {RAG} approach to query-focused
  summarization.
\newblock \emph{arXiv preprint arXiv:2404.16130}, 2024.
\newblock URL \url{https://arxiv.org/abs/2404.16130}.

\bibitem[Gururangan et~al.(2020)Gururangan, Marasovi{\'c}, Swayamdipta, Lo,
  Beltagy, Downey, and Smith]{gururangan2020dont}
Suchin Gururangan, Ana Marasovi{\'c}, Swabha Swayamdipta, Kyle Lo, Iz~Beltagy,
  Doug Downey, and Noah~A. Smith.
\newblock Don't stop pretraining: Adapt language models to domains and tasks.
\newblock In \emph{Proceedings of the 58th Annual Meeting of the Association
  for Computational Linguistics}, pages 8342--8360. Association for
  Computational Linguistics, 2020.
\newblock \doi{10.18653/v1/2020.acl-main.740}.
\newblock URL \url{https://aclanthology.org/2020.acl-main.740/}.

\bibitem[Hsieh et~al.(2023)Hsieh, Li, Yeh, Nakhost, Fujii, Ratner, Krishna,
  Lee, and Pfister]{hsieh2023distilling}
Cheng-Yu Hsieh, Chun-Liang Li, Chih-kuan Yeh, Hootan Nakhost, Yasuhisa Fujii,
  Alex Ratner, Ranjay Krishna, Chen-Yu Lee, and Tomas Pfister.
\newblock Distilling step-by-step! outperforming larger language models with
  less training data and smaller model sizes.
\newblock In \emph{Findings of the Association for Computational Linguistics:
  ACL 2023}, pages 8003--8017. Association for Computational Linguistics, 2023.
\newblock \doi{10.18653/v1/2023.findings-acl.507}.
\newblock URL \url{https://aclanthology.org/2023.findings-acl.507/}.

\bibitem[Wei et~al.(2024)Wei, Wang, Liu, Ding, and Zhang]{wei2024magicoder}
Yuxiang Wei, Zhe Wang, Jiawei Liu, Yifeng Ding, and Lingming Zhang.
\newblock Magicoder: Empowering code generation with {OSS}-instruct.
\newblock In \emph{Proceedings of the 41st International Conference on Machine
  Learning}, volume 235 of \emph{Proceedings of Machine Learning Research},
  pages 52632--52657. PMLR, 2024.
\newblock URL \url{https://proceedings.mlr.press/v235/wei24h.html}.

\bibitem[Hui et~al.(2024)Hui, Yang, Cui, Yang, Liu, Zhang, Liu, Zhang, Yu, Lu,
  Dang, Fan, Zhang, Yang, Men, Huang, Zheng, Miao, Quan, Feng, Ren, Ren, Zhou,
  and Lin]{hui2024qwen25coder}
Binyuan Hui, Jian Yang, Zeyu Cui, Jiaxi Yang, Dayiheng Liu, Lei Zhang, Tianyu
  Liu, Jiajun Zhang, Bowen Yu, Keming Lu, Kai Dang, Yang Fan, Yichang Zhang,
  An~Yang, Rui Men, Fei Huang, Bo~Zheng, Yibo Miao, Shanghaoran Quan, Yunlong
  Feng, Xingzhang Ren, Xuancheng Ren, Jingren Zhou, and Junyang Lin.
\newblock {Qwen2.5-Coder} technical report.
\newblock \emph{arXiv preprint arXiv:2409.12186}, 2024.
\newblock URL \url{https://arxiv.org/abs/2409.12186}.

\bibitem[{OpenAI}(2025)]{openai2025gpt41}
{OpenAI}.
\newblock Introducing {GPT-4.1} in the {API}, April 2025.
\newblock URL \url{https://openai.com/index/gpt-4-1/}.

\bibitem[{Gemma Team}(2026)]{gemmateam2026gemma4}
{Gemma Team}.
\newblock Gemma 4 technical report.
\newblock \emph{arXiv preprint arXiv:2607.02770}, 2026.
\newblock URL \url{https://arxiv.org/abs/2607.02770}.

\bibitem[{Mistral AI}(2025)]{mistralai2025devstral2}
{Mistral AI}.
\newblock Introducing: Devstral 2 and mistral vibe cli, December 2025.
\newblock URL \url{https://mistral.ai/news/devstral-2-vibe-cli/}.

\bibitem[Guo et~al.(2025)Guo, Yang, Zhang, et~al.]{guo2025deepseekr1}
Daya Guo, Dejian Yang, Haowei Zhang, et~al.
\newblock {DeepSeek-R1} incentivizes reasoning in {LLM}s through reinforcement
  learning.
\newblock \emph{Nature}, 645:\penalty0 633--638, 2025.
\newblock \doi{10.1038/s41586-025-09422-z}.
\newblock URL \url{https://doi.org/10.1038/s41586-025-09422-z}.

\bibitem[Ren et~al.(2020)Ren, Guo, Lu, Zhou, Liu, Tang, Sundaresan, Zhou,
  Blanco, and Ma]{codebleu}
Shuo Ren, Daya Guo, Shuai Lu, Long Zhou, Shujie Liu, Duyu Tang, Neel
  Sundaresan, Ming Zhou, Ambrosio Blanco, and Shuai Ma.
\newblock Codebleu: A method for automatic evaluation of code synthesis.
\newblock \emph{arXiv preprint arXiv:2009.10297}, 2020.

\bibitem[Yu et~al.(2025)Yu, Zhang, Zhu, et~al.]{yu2025dapo}
Qiying Yu, Zheng Zhang, Ruofei Zhu, et~al.
\newblock {DAPO}: An open-source {LLM} reinforcement learning system at scale.
\newblock In \emph{Advances in Neural Information Processing Systems},
  volume~38, 2025.
\newblock \doi{10.52202/085713-3775}.
\newblock URL \url{https://arxiv.org/abs/2503.14476}.

\bibitem[Shao et~al.(2024)Shao, Wang, Zhu, Xu, Song, Bi, Zhang, Zhang, Li, Wu,
  and Guo]{shao2024deepseekmath}
Zhihong Shao, Peiyi Wang, Qihao Zhu, Runxin Xu, Junxiao Song, Xiao Bi, Haowei
  Zhang, Mingchuan Zhang, Y.~K. Li, Y.~Wu, and Daya Guo.
\newblock {DeepSeekMath}: Pushing the limits of mathematical reasoning in open
  language models.
\newblock \emph{arXiv preprint arXiv:2402.03300}, 2024.
\newblock URL \url{https://arxiv.org/abs/2402.03300}.

\bibitem[Liu et~al.(2023{\natexlab{a}})Liu, Zhu, Xiao, Fu, Han, Wei, and
  Ye]{liu2023rltf}
Jiate Liu, Yiqin Zhu, Kaiwen Xiao, Qiang Fu, Xiao Han, Yang Wei, and Deheng Ye.
\newblock {RLTF}: Reinforcement learning from unit test feedback.
\newblock \emph{Transactions on Machine Learning Research}, 2023{\natexlab{a}}.
\newblock ISSN 2835-8856.
\newblock URL \url{https://openreview.net/forum?id=hjYmsV6nXZ}.

\bibitem[Mukherjee et~al.(2023)Mukherjee, Mitra, Jawahar, Agarwal, Palangi, and
  Awadallah]{mukherjee2023orca}
Subhabrata Mukherjee, Arindam Mitra, Ganesh Jawahar, Sahaj Agarwal, Hamid
  Palangi, and Ahmed Awadallah.
\newblock Orca: Progressive learning from complex explanation traces of
  {GPT-4}.
\newblock \emph{arXiv preprint arXiv:2306.02707}, 2023.
\newblock URL \url{https://arxiv.org/abs/2306.02707}.

\bibitem[Zelikman et~al.(2022)Zelikman, Wu, Mu, and Goodman]{zelikman2022star}
Eric Zelikman, Yuhuai Wu, Jesse Mu, and Noah~D. Goodman.
\newblock {STaR}: Bootstrapping reasoning with reasoning.
\newblock In \emph{Advances in Neural Information Processing Systems},
  volume~35, pages 15476--15488, 2022.
\newblock URL
  \url{https://papers.nips.cc/paper_files/paper/2022/hash/639a9a172c044fbb64175b5fad42e9a5-Abstract-Conference.html}.

\bibitem[Luong et~al.(2024)Luong, Zhang, Jie, Sun, Jin, and Li]{luong2024reft}
Trung~Quoc Luong, Xinbo Zhang, Zhanming Jie, Peng Sun, Xiaoran Jin, and Hang
  Li.
\newblock {ReFT}: Reasoning with reinforced fine-tuning.
\newblock In \emph{Proceedings of the 62nd Annual Meeting of the Association
  for Computational Linguistics}, pages 7601--7614. Association for
  Computational Linguistics, 2024.
\newblock \doi{10.18653/v1/2024.acl-long.410}.
\newblock URL \url{https://aclanthology.org/2024.acl-long.410/}.

\bibitem[{OpenAI}(2024)]{openai2024gpt4o}
{OpenAI}.
\newblock {GPT-4o} system card.
\newblock \emph{arXiv preprint arXiv:2410.21276}, 2024.
\newblock URL \url{https://arxiv.org/abs/2410.21276}.

\bibitem[{OpenAI}(2026)]{openai2026gpt56}
{OpenAI}.
\newblock {GPT-5.6}: Frontier intelligence that scales with your ambition,
  2026.
\newblock URL \url{https://openai.com/index/gpt-5-6/}.

\bibitem[{Qwen Team}(2026)]{qwenteam2026qwen36}
{Qwen Team}.
\newblock {Qwen3.6-27B}: Flagship-level coding in a {27B} dense model, April
  2026.
\newblock URL \url{https://qwen.ai/blog?id=qwen3.6-27b}.

\bibitem[Belcak et~al.(2025)Belcak, Heinrich, Diao, Fu, Dong, Muralidharan,
  Lin, and Molchanov]{belcak2025small}
Peter Belcak, Greg Heinrich, Shizhe Diao, Yonggan Fu, Xin Dong, Saurav
  Muralidharan, Yingyan~Celine Lin, and Pavlo Molchanov.
\newblock Small language models are the future of agentic {AI}, 2025.
\newblock URL \url{https://arxiv.org/abs/2506.02153}.

\bibitem[Park et~al.(2025)Park, Jiang, Wang, Paul, and Tang]{park2025llamaduo}
Chansung Park, Juyong Jiang, Fan Wang, Sayak Paul, and Jing Tang.
\newblock {LlamaDuo}: {LLMOps} pipeline for seamless migration from service
  {LLM}s to small-scale local {LLM}s.
\newblock In \emph{Proceedings of the 63rd Annual Meeting of the Association
  for Computational Linguistics (Volume 1: Long Papers)}, pages 33194--33215.
  Association for Computational Linguistics, 2025.
\newblock \doi{10.18653/v1/2025.acl-long.1592}.
\newblock URL \url{https://aclanthology.org/2025.acl-long.1592/}.

\bibitem[Liu et~al.(2023{\natexlab{b}})]{liu2023chipnemo}
Mingjie Liu et~al.
\newblock {ChipNeMo}: Domain-adapted {LLM}s for chip design.
\newblock \emph{arXiv preprint arXiv:2311.00176}, 2023{\natexlab{b}}.
\newblock URL \url{https://arxiv.org/abs/2311.00176}.

\bibitem[Tuteja and Bedi(2026)]{tuteja2026grounding}
Shivansh Tuteja and Jatin Bedi.
\newblock Grounding enterprise data for agentic {AI}: A semantic approach to
  vertical data lineage using small language models.
\newblock In \emph{AAAI 2026 Workshop on Agentic AI Benchmarks and Applications
  for Enterprise Tasks}, 2026.
\newblock URL \url{https://www.tuteja.in/}.
\newblock Workshop-paper metadata reported by the authors; no public
  proceedings version located.

\bibitem[Parciak et~al.(2024)Parciak, Vandevoort, Neven, Peeters, and
  Vansummeren]{parciak2024schema}
Marcel Parciak, Brecht Vandevoort, Frank Neven, Liesbet~M. Peeters, and Stijn
  Vansummeren.
\newblock Schema matching with large language models: An experimental study.
\newblock In \emph{Proceedings of the VLDB 2024 Workshop on Tabular Data
  Analysis}, 2024.
\newblock URL
  \url{https://www.vldb.org/workshops/2024/proceedings/TaDA/TaDA.8.pdf}.

\bibitem[Li et~al.(2025)Li, Guo, Gao, Yang, and Kang]{li2025lineage}
Zhangti Li, Wenbin Guo, Yabing Gao, Di~Yang, and Lin Kang.
\newblock A large language model-based approach for data lineage parsing.
\newblock \emph{Electronics}, 14\penalty0 (9):\penalty0 1762, 2025.
\newblock \doi{10.3390/electronics14091762}.
\newblock URL \url{https://doi.org/10.3390/electronics14091762}.

\bibitem[Ouyang et~al.(2022)Ouyang, Wu, Jiang, Almeida, Wainwright, Mishkin,
  Zhang, Agarwal, Slama, Ray, Schulman, Hilton, Kelton, Miller, Simens, Askell,
  Welinder, Christiano, Leike, and Lowe]{ouyang2022training}
Long Ouyang, Jeff Wu, Xu~Jiang, Diogo Almeida, Carroll~L. Wainwright, Pamela
  Mishkin, Chong Zhang, Sandhini Agarwal, Katarina Slama, Alex Ray, John
  Schulman, Jacob Hilton, Fraser Kelton, Luke Miller, Maddie Simens, Amanda
  Askell, Peter Welinder, Paul Christiano, Jan Leike, and Ryan Lowe.
\newblock Training language models to follow instructions with human feedback.
\newblock In \emph{Advances in Neural Information Processing Systems},
  volume~35, pages 27730--27744, 2022.
\newblock URL \url{https://arxiv.org/abs/2203.02155}.

\bibitem[Lambert et~al.(2025)Lambert, Morrison, Pyatkin, Huang, Ivison,
  Brahman, Miranda, Liu, Dziri, Lyu, Gu, Malik, Graf, Hwang, Yang, Le~Bras,
  Tafjord, Wilhelm, Soldaini, Smith, Wang, Dasigi, and
  Hajishirzi]{lambert2025tulu3}
Nathan Lambert, Jacob Morrison, Valentina Pyatkin, Shengyi Huang, Hamish
  Ivison, Faeze Brahman, Lester James~V. Miranda, Alisa Liu, Nouha Dziri, Xinxi
  Lyu, Yuling Gu, Saumya Malik, Victoria Graf, Jena~D. Hwang, Jiangjiang Yang,
  Ronan Le~Bras, Oyvind Tafjord, Chris Wilhelm, Luca Soldaini, Noah~A. Smith,
  Yizhong Wang, Pradeep Dasigi, and Hannaneh Hajishirzi.
\newblock {T\"ulu 3}: Pushing frontiers in open language model post-training.
\newblock In \emph{Second Conference on Language Modeling}, 2025.
\newblock URL \url{https://openreview.net/forum?id=i1uGbfHHpH}.

\end{thebibliography}

\newpage
\appendix
\setcounter{table}{0}
\renewcommand{\thetable}{A.\arabic{table}}
\renewcommand{\theHtable}{A.\arabic{table}}
\renewcommand{\thelstlisting}{A.\arabic{lstlisting}}
\renewcommand{\theHlstlisting}{A.\arabic{lstlisting}}
\section{Experimental Details}
\label{app:setup}

\subsection{Data and split}

We use a benchmark of 50 complete pipelines and 1,700 annotated
targets: 19 easy, 22 medium, and 9 hard pipelines~\citep{yin2025schema}.  The
pipelines were collected across randomly sampled business families.  A
difficulty-stratified split assigns whole pipeline GUIDs to train/dev/test:
28/7/15 pipelines and 999/195/506 target columns.  Table~\ref{tab:split}
reports the resulting composition. All traces used for
learning are filtered back to the 28 training pipelines; no target column from
a dev or test pipeline is used for SFT or GRPO.
Tables~\ref{tab:dev-results} and~\ref{tab:downstream-results} therefore report
results on the development split: the seven dev pipelines and their 195 target
columns.  The 15 test pipelines stay sealed until the fine-tuning protocol is
finalized and the best compact model has been selected on the development
split, so that the test split can later provide a single unbiased estimate of
generalization.

Whole-pipeline, GUID-disjoint assignment
matches the benchmark's intended unit of generalization: an unseen complete
pipeline rather than another target from a seen pipeline.
A source-only audit
found no byte-identical or literal-normalized duplicate scripts; it also found
21 cross-split output-reference edges and four shared file assets.  These
dependencies characterize reuse in enterprise code and do not change the
GUID-level separation.  A stricter business-family-independent evaluation will
require extending the dataset with more pipeline scripts and is future work.

\begin{table}[H]
  \caption{Difficulty-stratified split over whole pipelines.
  Every target column of a pipeline falls in the same split.
  Stratification quotas are defined over pipelines, so target columns are not
  balanced across difficulties.}
  \label{tab:split}
  \centering
  \small
  \setlength{\tabcolsep}{6pt}
  \begin{tabular}{@{}lrrrrrrrr@{}}
    \toprule
    & \multicolumn{4}{c}{Pipelines} & \multicolumn{4}{c}{Target columns} \\
    \cmidrule(lr){2-5}\cmidrule(l){6-9}
    Split & Easy & Medium & Hard & All & Easy & Medium & Hard & All \\
    \midrule
    Train & 11 & 12 & 5 & 28 & 214 & 296 & 489 & 999 \\
    Dev   &  3 &  3 & 1 &  7 &  40 & 136 &  19 & 195 \\
    Test  &  5 &  7 & 3 & 15 & 234 & 178 &  94 & 506 \\
    \midrule
    Total & 19 & 22 & 9 & 50 & 488 & 610 & 602 & 1,700 \\
    \bottomrule
  \end{tabular}
\end{table}

\subsection{Distillation and supervised fine-tuning}

The GPT-4.1 teacher uses temperature 0.5 and seed $37+r$ in generation round
$r$, with up to three candidate-generation rounds to obtain a trace above the 0.95
SLiCE threshold.  Training records contain the full pipeline in the system
context, a target-column request, and a completion with \texttt{<think>} and
four-key \texttt{<answer>} blocks.  The Qwen2.5-Coder-7B Base student is trained
with completion-only packed LoRA (rank 16, alpha 32, dropout 0.05, all linear layers), BF16,
learning rate $10^{-4}$ with cosine decay, three epochs, effective batch size
eight, maximum length 24,576, fused AdamW, and seed 42.  Teacher provenance records an Azure
deployment alias (\texttt{gpt-4.1}), not an immutable dated snapshot.

\subsection{Reinforcement fine-tuning}

Both GRPO conditions load the same SFT adapter.  Each update samples eight
rollouts at temperature 1.0 and top-$p$ 0.95.  Each condition runs 25 optimizer
updates with learning rate $5\!\times\!10^{-6}$, effective batch size eight,
clipping $\epsilon=0.2$, fused AdamW, DAPO loss, no reference-model KL
($\beta=0$), and seed 42.  The two conditions share this configuration and
differ only in the reward: SLiCE in Eq.~\ref{eq:slice} for one and Graded SLiCE
in Eq.~\ref{eq:graded} for the other.  Both reinforcement rows of
Table~\ref{tab:dev-results} come from this single training seed, so the two
rewards are reported as point estimates rather than as a ranking that would
hold across seeds.  Wider training-seed and pipeline coverage is left to future
work.

\subsection{Lineage evaluation protocol}

Model training uses seed 42, while lineage evaluation and the paired bootstrap
use seed 37.  The full-dev vLLM evaluation uses the
\texttt{eval\_cot1\_frozen\_train\_reference\_v1} prompt protocol, temperature
0.2, top-$p$ 0.95, a 10,000-token ceiling, and the SLiCE scorer.
All candidates complete 195/195 records.  The paired bootstrap samples the
seven pipelines 10,000 times.  Because only one training seed and
seven independent development units are available, uncertainty is dominated by
training and pipeline sampling rather than target-column count.

The protocol pairs a system message, which states the task, the required
two-section output, and the four-field answer shape, with a user message that
names one target column.  The system message closes with a single reference
example: a pipeline script, query, reasoning, and four-field answer taken from
one training pipeline.  That example is pinned by content hash together with
the dataset and the split manifest, and the loader rejects any reference whose
pipeline falls in the dev or test split.  Every evaluated model therefore
receives the same demonstration, and no held-out pipeline enters the prompt.
Listing~\ref{lst:eval-prompt} gives the template; braces mark the
fields filled in per record.

\providecommand{\nolinenumbers}{}\nolinenumbers
\begin{lstlisting}[style=promptstyle,caption={The
\texttt{eval\_cot1\_frozen\_train\_reference\_v1} evaluation prompt, abridged.
Both messages keep their original structure and wording; braces mark per-record
fields and ellipses mark omitted answer-shape and rule text.},
label={lst:eval-prompt}]
=== SYSTEM MESSAGE ===

You are a data lineage analysis assistant. Analyze the provided data generation script and trace the lineage of the target column specified by the user.

Return exactly two sections:
1. <think> ... </think>
2. <answer> {
    "source_schema": "...", 
    "source_table": "...", 
    "transformation": "...", 
    "aggregation": "..."
} </answer>

Rules:
- The answer must be a valid dictionary containing all four keys.
- ...
- Explain in <think> how every value in <answer> follows from the script.

Data Pipeline Script:
{target pipeline script}

---
Frozen train-split reference example

Reference Pipeline Script:
{reference pipeline script}

Reference Query:
{reference query}

Reference Response:
<think>
{reference reasoning}
</think>
<answer>
{reference four-field answer}
</answer>

Use this reference only as a guide to the required reasoning and answer format.
Analyze the task pipeline independently.

=== USER MESSAGE ===

Find the schema lineage for {target column} in the table {final table}
\end{lstlisting}
\providecommand{\linenumbers}{}\linenumbers

\subsection{Agentic Text-to-SQL protocol}
\label{app:agentic}

As Figure~\ref{fig:overview} shows, lineage extraction and text-to-SQL
execution are separate stages.  The downstream SQL agent runs GPT-5.6 Sol
Medium through the OpenAI Responses API.  One sampled output for each of the
195 target columns is assembled into frozen full-pipeline context; the SQL
agent cannot call or update the lineage producer.  The five reported
conditions are No lineage, SFT, SLiCE GRPO, Graded SLiCE GRPO, and expert gold.
On lineage-dependent questions, every condition receives identical fixture
identifier/function mappings and fixture scope.  For reporting, No lineage
denotes the metadata-only ablation (\texttt{schema\_only} in the implementation):
both \texttt{schema\_lineage} and \texttt{missing\_lineage} are empty.  Each
other condition adds its producer-specific lineage; schema-control questions
receive no auxiliary context.  Seven pipelines each contribute four
lineage-dependent questions and one schema-control question, repeated three
times without a model seed, for $7\times5\times3\times5=525$ reported episodes.
The No-lineage condition was run later under the same SQL agent and protocol; an
auxiliary context-free diagnostic matched its 23/84 aggregate EX (4/4/76 paired
wins/losses/ties, $p=1$) but is omitted from Table~\ref{tab:downstream-results}.
A local
DuckDB database supplies synthetic rows selected to expose filter, join,
aggregation, and edge-case errors.  Execution accuracy compares query results,
not SQL strings, after at most three attempts.  Repeated API calls for a question
are paired but correlated; the seven pipelines remain the independent units.
The synthetic fixtures, one SQL-agent model, and development-only questions
limit external validity.  Identical aggregate accuracy in the auxiliary
context-free and metadata-only conditions means that fixture metadata produced
no net aggregate improvement in this run; it does not establish equivalence.

\subsection{Compute and cost accounting}

Local training used one RunPod H100 80GB GPU and at least 60~GB of persistent
storage; vLLM evaluation used one RunPod H100 NVL (95,830~MiB visible memory)
with 350~GB of container storage.

\begin{table}[H]
  \caption{Local compute for experiments reported in the main tables.  Every
  run used one H100 GPU.}
  \label{tab:compute-accounting}
  \centering
  \small
  \setlength{\tabcolsep}{8pt}
  \begin{tabular}{@{}lr@{}}
    \toprule
    Run & H100 GPU-hours \\
    \midrule
    SFT training & 1.320 \\
    SLiCE GRPO training & 0.263 \\
    Graded SLiCE GRPO training & 0.272 \\
    Qwen2.5-Coder-7B Base evaluation & 0.255 \\
    SFT evaluation & 0.157 \\
    SLiCE GRPO evaluation & 0.150 \\
    Graded SLiCE GRPO evaluation & 0.156 \\
    Qwen3.6-27B evaluation & 0.532 \\
    Qwen2.5-Coder-32B evaluation & 0.192 \\
    Devstral-Small-2-24B evaluation & 0.130 \\
    Gemma-4-12B evaluation & 0.129 \\
    \midrule
    \textbf{Reported local total} & \textbf{3.554} \\
    \bottomrule
  \end{tabular}
\end{table}

Hosted workers do not expose their hardware.  The GPT-4o and GPT-5.6 Sol
extraction references each use 195 sequential requests (814.0 and 2,180.9
seconds).  The downstream experiment uses 525 episodes, with 9,757.2 seconds
of summed request latency.  The teacher
artifacts retain 1,700 accepted traces, 999 of which are used for SFT, but
request-level usage was not retained; hosted workloads are therefore excluded
from GPU-hours.

The broader project also includes preliminary and diagnostic runs.  After
deduplicating shared evaluation sessions, logged local compute is at least
9.025 H100 GPU-hours.  Untimed setup or failed runs and provider-managed
compute are excluded, so this remains a lower bound.

\subsection{Assets and planned release}
\label{app:assets}

Table~\ref{tab:assets} lists every existing asset with the exact revision or
version used and its license.  Model creators are cited in
Table~\ref{tab:dev-results}.  Hosted OpenAI models were accessed under the
applicable provider terms.  The production-derived benchmark is proprietary,
was used within its existing authorized research setting, and is not
redistributed by this submission.

\begin{table}[H]
  \caption{Existing assets, pinned revisions or versions, and licenses.  Model
  rows give the Hugging Face commit that was loaded.  A slash lists the two
  versions recorded across the training and evaluation environments.}
  \label{tab:assets}
  \centering
  \small
  \setlength{\tabcolsep}{6pt}
  \begin{tabular}{@{}lll@{}}
    \toprule
    Asset & Revision or version & License \\
    \midrule
    \multicolumn{3}{@{}l}{\emph{Open-weight checkpoints}} \\
    \href{https://huggingface.co/Qwen/Qwen2.5-Coder-7B}{Qwen2.5-Coder-7B Base}
      & \texttt{c635280e} & Apache-2.0 \\
    \href{https://huggingface.co/Qwen/Qwen2.5-Coder-32B-Instruct}{Qwen2.5-Coder-32B-Instruct}
      & \texttt{381fc969} & Apache-2.0 \\
    \href{https://huggingface.co/Qwen/Qwen3.6-27B}{Qwen3.6-27B}
      & \texttt{6a9e13bd} & Apache-2.0 \\
    \href{https://huggingface.co/google/gemma-4-12B-it}{Gemma-4-12B-it}
      & \texttt{707f0a3b} & Apache-2.0 \\
    \href{https://huggingface.co/mistralai/Devstral-Small-2-24B-Instruct-2512}{Devstral-Small-2-24B-Instruct-2512}
      & \texttt{55c5b41e} & Apache-2.0 \\
    \midrule
    \multicolumn{3}{@{}l}{\emph{Software}} \\
    \href{https://github.com/huggingface/transformers}{Transformers}
      & 4.56.1 / 5.14.1 & Apache-2.0 \\
    \href{https://github.com/huggingface/trl}{TRL}
      & 0.24.0 / 1.8.0 & Apache-2.0 \\
    \href{https://github.com/huggingface/peft}{PEFT}
      & 0.19.1 & Apache-2.0 \\
    \href{https://github.com/vllm-project/vllm}{vLLM}
      & 0.10.2 / 0.26.0 & Apache-2.0 \\
    \href{https://github.com/langchain-ai/langchain}{LangChain}
      & 1.3.15 & MIT \\
    \href{https://github.com/duckdb/duckdb}{DuckDB}
      & 1.5.5 & MIT \\
    \bottomrule
  \end{tabular}
\end{table}

All released artifacts are linked from the project page at
\url{https://yiwei-chen.github.io/lineage-lm/}: the trained compact-model checkpoint on Hugging Face
with a model card, a base-compatible license, checkpoint provenance, training
and evaluation configurations, intended use, and measured limitations; and the
DuckDB text-to-SQL questions and their synthetic fixtures with schemas,
expected results, and evaluation instructions.  The release excludes
proprietary pipeline scripts, annotations, and sensitive business logic.

\end{document}